\documentclass[10pt,twocolumn,letterpaper]{article}
\usepackage{graphicx}
\usepackage{amsmath}
\usepackage{booktabs}
\usepackage[numbers,sort&compress]{natbib}
\usepackage[hidelinks]{hyperref}
\newcommand{\teamname}{Focus AI x Safe AI}
\newcommand{\trackname}{Track 2: HA-VLN 2.0}

\title{\textbf{Propose, then Execute: A Fine-Tuned VLM Navigator\\
  with a Lattice Map Executor for Human-Aware VLN}\\[0.4em]
  \large RoboWorld Challenge 2026 Technical Report\\
  \normalsize \trackname\enspace\textbar\enspace\teamname}
\author{Hoseong Kim$^{1}$\hspace{1.2em}Jay Shim$^{1}$\hspace{1.2em}Junwon Son$^{1}$\hspace{1.2em}Rakwon Choi$^{1}$\hspace{1.2em}Younggi Kim$^{1}$\\
  Hyungmo Koo$^{2}$\hspace{1.2em}Seokjun Lee$^{2}$\hspace{1.2em}Myeongsu Kang$^{2}$\hspace{1.2em}Areum Kim$^{2}$\hspace{1.2em}Wonseop Lee$^{1,*}$\\[0.3em]
  \normalsize $^{1}$Safe AI \qquad $^{2}$Focus AI\\
  \small $^{*}$Corresponding author}
\date{}

\begin{document}
\maketitle

\begin{abstract}
In human-aware vision-and-language navigation, an agent must follow route
instructions while avoiding people in motion. We separate route interpretation
from motion planning. A Qwen3-VL-4B navigator initialized from SimpleVLN
proposes short moves. A map executor uses onboard RGB-D and the agent's pose
to plan each move with lattice A*, accounting for nearby people and learned
collision risk. We train the navigator with rejection-sampling fine-tuning
(RFT) and group relative policy optimization (GRPO) with the executor in
the loop. On the 300 \texttt{val\_unseen} episodes used for model selection,
adding only the map executor raised SimpleVLN's local score from
20.58 to 38.57. Our final system scored 45.05. Our team placed fifth in
Track~2 on the official test set and passed the organizers' reproducibility check.
\end{abstract}

\begin{figure*}[!t]
  \centering
  \includegraphics[width=\linewidth]{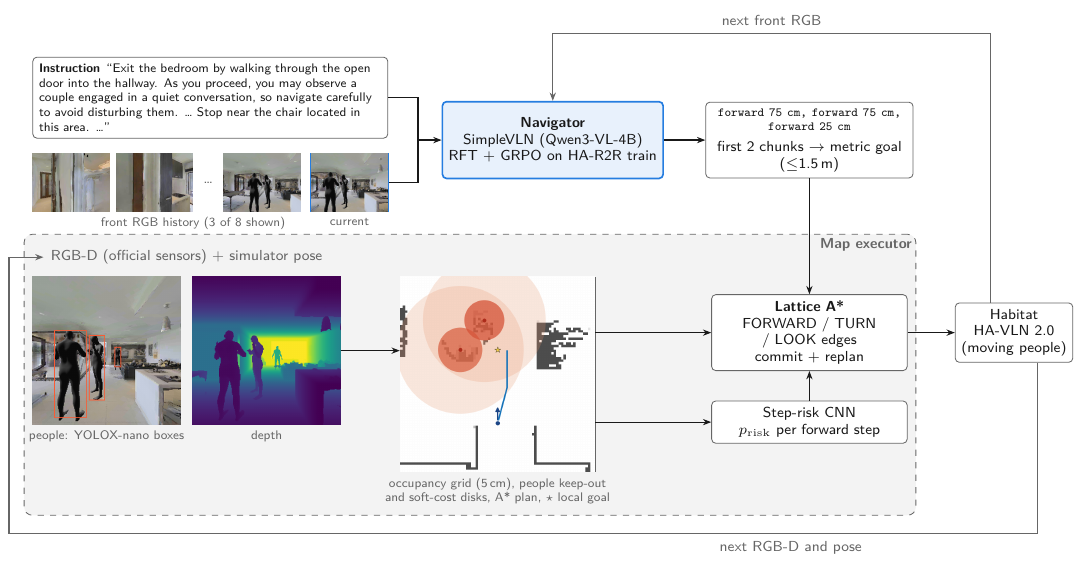}
  \caption{The navigator proposes a short move from the instruction and RGB
  history. The executor converts the first two chunks into a local goal
  ($\star$) at most 1.5\,m away and plans on a robot-centered map
  built from RGB-D and pose. Turn-only proposals bypass the planner.
  The navigator receives RGB frames without depth or a map.
  YOLOX detections and depth define disks around people. The planner
  excludes the disk interiors and penalizes nearby steps, then returns
  control to the navigator when it reaches or abandons the local goal.
  The blue dot marks the robot facing up. Dark gray cells mark obstacles.
  The map extends 3\,m ahead, so only two of the three detected people
  appear in the crop. The images, map and
  plan reconstruct query 21 of the local validation episode in
  Fig.~\ref{fig:results} (marker 1). The plan matches the recorded actions. It bends right around two people
  on the left and ends within 0.2\,m of the local goal.}
  \label{fig:framework}
\end{figure*}

\section{Introduction}
\label{sec:intro}
The RoboWorld Challenge 2026~\cite{roboworld2026}, associated with the
RoboPAD Workshop at NeurIPS 2026, studies embodied world modeling for robotics
and autonomous driving. Its three tracks evaluate complementary settings:
open-loop visual navigation (WorldNav), closed-loop social navigation
(HA-VLN 2.0), and safety-aware autonomous driving (SafeDrive-VLA).
Across these settings, agents must ground language in observations and
select actions under different feedback and safety constraints.

In Track~2, the agent navigates indoor scenes from
Matterport3D~\cite{mp3d} rendered in Habitat~\cite{habitat} with moving
people. It receives an English instruction and a forward-facing RGB-D
view. The rules also allow the agent to read its own pose. The agent has
500 actions to reach the goal. It can move forward 0.25\,m, turn
$15^\circ$ left or right, look up or down, or stop.

The official score combines success rate (SR), mean navigation error in meters
(NE), collision rate (CR), and mean adjusted collision count per
episode (TCR). SR is the fraction of episodes in which the agent
stops within 3\,m of the goal with zero adjusted collisions. CR divides
the number of episodes with at least one adjusted collision by the
number of human-influenced episodes.
\begin{align*}
\mathrm{Score} = 100\,&\big(0.8\,\mathrm{SR} + 0.2\,\tfrac{3}{3+\mathrm{NE}}\big)\\
\times&\big(0.7 + 0.3\,[0.75(1-\mathrm{CR}) + 0.25\,\tfrac{1}{1+\mathrm{TCR}}]\big).
\end{align*}

A single adjusted collision can invalidate an otherwise successful stop.
This makes the distinction between a useful direction and a safe
action important. For example, a route may lead past two people in a
hallway. A proposal to go forward can correctly identify the route
even when the agent must first turn to pass them. We therefore separate
route interpretation from local planning. The system verified by the
organizers has two components.
\begin{itemize}
  \setlength{\itemsep}{1pt}
  \item \textbf{Navigator.} A vision-language model (VLM) proposes
        short action sequences. We start with the Qwen3-VL-4B~\cite{qwen3vl}
        checkpoint from SimpleVLN~\cite{simplevln}. We train it on
        HA-R2R~\cite{havln} using RFT~\cite{rft} and GRPO~\cite{grpo}
        with the executor in the loop.
  \item \textbf{Map executor.} We turn each proposal into a local goal
        and use A* to plan over the robot's action lattice. The planner
        uses a map built from onboard RGB-D and pose to penalize
        proximity to people and risky forward steps.
\end{itemize}

\section{Related Work}
\paragraph{Previous challenges.}
RoboWorld builds on three earlier competitions. RoboDepth (ICRA 2023)
studied depth estimation under out-of-distribution corruptions~\cite{robodepth}.
RoboDrive (ICRA 2024) broadened the scope to robust autonomous driving
perception across several tasks~\cite{robodrive}. RoboSense (IROS 2025)
extended the focus to robot sensing and navigation across different
platforms and environments~\cite{robosense}.

\paragraph{Track benchmarks.}
WorldNav builds on language-conditioned visual navigation: given one initial
egocentric RGB image and an instruction, the agent predicts a trajectory
without intermediate observations~\cite{worldnav}. HA-VLN 2.0 benchmarks
instruction following in dynamic multi-human environments; the track uses
its continuous navigation setting~\cite{havln}. SafeDrive-VLA draws on
a benchmark that evaluates whether a driving agent follows feasible
language instructions and responds appropriately when they conflict
with traffic conditions~\cite{safedrivevla}.

\paragraph{VLN in continuous environments.}
R2R~\cite{r2r} posed instruction following on a navigation graph; VLN-CE~\cite{vlnce}
moved it to continuous Habitat scenes with low-level actions, and HA-VLN 2.0
extends this setting with moving people~\cite{havln}. Modular agents such as
ETPNav~\cite{etpnav} predict waypoints, build a topological map online, and
hand each subgoal to a simple controller; this decoupling of high-level
choice and low-level motion is a precedent for our design.

\paragraph{Training VLM navigators.}
Recent work fine-tunes large VLMs to emit navigation actions from video and
instruction, e.g., NaVILA~\cite{navila}, StreamVLN~\cite{streamvln}, and
LightNav-0~\cite{lightnav}. SimpleVLN~\cite{simplevln}, our starting point,
predicts short sequences of actions in text. Rejection-sampling fine-tuning
(RFT)~\cite{rft} trains a model on its own filtered successes.
GRPO~\cite{grpo} optimizes a policy with group-relative
advantages and no learned critic.

\paragraph{Map-based planning.}
Our executor builds on occupancy grids~\cite{occgrid} and state-lattice
search~\cite{lattice} and treats people found by a public detector
(YOLOX~\cite{yolox}) as tracked obstacles kept apart from the static map. It plans directly over the
robot's discrete actions toward goals that the VLM proposes in text, and adds
a learned per-step collision risk to the search cost.

\section{Method}
The navigator proposes a motion and the executor chooses how to carry
it out (Fig.~\ref{fig:framework}). The executor can move, turn or change
the camera tilt. The local planner does not decide when to stop.

\subsection{Navigator}
We initialize Qwen3-VL-4B~\cite{qwen3vl} from the public SimpleVLN RL
checkpoint~\cite{simplevln} and fine-tune it as described in
Sec.~\ref{sec:training}. The navigator sees the route instruction and RGB
images. Depth and pose are reserved for the executor. We keep the most
recent 200 views from the initial observation and subsequent moves and
turns. We sample up to eight earlier views uniformly, including both
endpoints, and append the current view. At the first query, the initial
view also serves as history. Each $224\times224$ image is center-cropped
to 4:3 and resized to $640\times480$.

We decode up to 512 tokens at temperature 0.3 and top-$p$ 0.95, with
a seed determined by the episode ID and query index. The example below
uses the verified prompt template and the recorded output for query 21
in Fig.~\ref{fig:framework}. The route instruction is excerpted from the
episode. Brackets indicate images or omitted text. The output is complete.

\par\smallskip
\noindent\begin{minipage}{\linewidth}
\setlength{\parindent}{0pt}
\raggedright
\hrule height 0.6pt\smallskip
{\bfseries System prompt}\par
{\ttfamily You are a visual language navigation model.}\par
\smallskip\hrule height 0.25pt\smallskip
{\bfseries User prompt}\par
{\ttfamily
Imagine you are a robot programmed for navigation tasks.
You have been given a video of historical observations\par
{\normalfont\itshape [Eight historical RGB frames]}\par
and an image of the current observation\par
{\normalfont\itshape [Current RGB frame]}\par
Your assigned task is: \textquotesingle{}Exit the bedroom by walking through the open door into the hallway.
[...] Stop near the chair located in this area. [...]\textquotesingle{}.
Analyze this series of images to decide your next move,
which could involve turning left or right by a specific degree or moving
forward a certain distance.\par}
\smallskip\hrule height 0.25pt\smallskip
{\bfseries Example output}\par
{\ttfamily forward 75 cm, forward 75 cm, forward 25 cm}\par
\smallskip\hrule height 0.6pt
\end{minipage}\par

\paragraph{From text to a metric goal.}
In this example, the first two chunks specify a goal 1.5\,m ahead.
We ignore the third chunk. In general, we use the first two parsed chunks, quantize each to at most three primitive
steps (0.25\,m or 15$^\circ$), and integrate them from the current pose into a
relative goal position and heading, so a goal lies at most 1.5\,m away. A
goal that requires moving is handed to the executor with a budget of the
requested forward and turn primitives plus two (looks count only toward the
episode budget); the goal counts as reached within 0.2\,m, and on arrival the
robot turns to the integrated heading. Turn-only answers are executed directly.
If two successive plans produce no movement or turn, a fallback
executes the proposed primitives directly, skipping blocked forward
steps. This fallback is limited to eight uses per episode. A
\texttt{STOP} chunk ends the episode unless the move before it in the same
answer stopped short of its goal after executing some forward steps or
turns; in that case the navigator is queried again. The controller also
stops automatically after three consecutive queries with no stop request
and no forward or turn action. The 500-action budget reserves the final \texttt{STOP}.

\subsection{Map executor}
\paragraph{Map.} Each depth frame (256$\times$256, subsampled to
64$\times$64, ranges up to 4\,m) is back-projected with the agent pose.
Scanning each depth column upward from the floor, we label samples more than
0.20\,m above the local ground (and at most 1.6\,m above the feet) as
obstacles and samples near foot height as floor evidence, and accumulate them in a 5\,cm occupancy
grid~\cite{occgrid} with one layer per 0.5\,m bin of agent height. A cell is
an obstacle when it has at least two obstacle samples (or one, next to
another cell with obstacle samples) and at least half as many obstacle as
floor samples,
so repeated free views can clear spurious obstacles. A forward step that
advances less than 5\,cm, judged from consecutive poses, marks the cells just
ahead as permanent obstacles. For stairs, obstacle samples no higher than
0.25\,m above the cell's walkable ground are not counted as obstacles there,
and cells whose obstacle tops are at most 0.23\,m above nearby walkable
ground are inferred as stair treads. Both rules are skipped in cells with at
least two obstacle samples inside boxes of furniture classes detected by
YOLOX, so that sofas and beds are not mistaken for steps.

An optional look-around updates the map at the first move, in unexplored
areas, or when the robot gets stuck. The robot tilts the camera down,
turns $360^\circ$ in place, and restores the camera tilt. These frames
are excluded from the navigator's RGB history.

\paragraph{People.} A COCO-pretrained YOLOX-nano detector~\cite{yolox} runs on
RGB frames taken with the camera level, and detections with confidence at
least 0.35 are kept. Depth inside each person box places the person as a disk
(radius 0.15--0.35\,m, behind the visible front surface), and obstacle
samples inside the box are kept out of the static map to reduce false static
obstacles. Each detection updates the nearest tracked disk within 0.6\,m,
and a disk is dropped after three frames in view without a detection. A move
that would bring the robot body within 0.15\,m of a disk is forbidden
(unless the robot already starts that close and the move increases its
clearance), and a soft cost applies up to a body clearance of 1.0\,m.

\paragraph{Lattice A*.} The planner searches over states
(position on a 5\,cm grid, one of 24 headings, camera tilt) whose edges are
exactly \texttt{MOVE\_FORWARD} 0.25\,m, \texttt{TURN\_LEFT/RIGHT} 15$^\circ$
and \texttt{LOOK\_DOWN/UP}~\cite{lattice}. A forward edge may not pass
within about 0.2\,m of an obstacle (robot radius 0.10\,m plus margins)
unless, as for people, the robot already starts that close and the step
increases its clearance without the robot body touching an obstacle; its
cost is
\begin{equation*}
c_{\text{fwd}} = 1 + \bar{c}_{\text{clear}} + 4\,u_{\text{blind}} + 160\,p_{\text{risk}},
\end{equation*}
where $\bar{c}_{\text{clear}}$ is the mean, over five swept points, of each
point's cost: linear proximity costs to static obstacles (weight 3, out to
0.30\,m) and people (weight 3, out to 1.0\,m), plus 0.5 if the point has
never been seen; $u_{\text{blind}}$ is the share of the robot's
swept body that has never been observed (cells that a planned look will
reveal count as observed); and $p_{\text{risk}}$ is the learned step risk
below. Turns and looks cost 1, and a replan's first turn costs 0.5 more
if it reverses the previous turn. In the search, a \texttt{LOOK\_DOWN} is
allowed only when it would
reveal never-seen cells 0.4--1.0\,m ahead and no person is within 0.6\,m, so the
planner itself decides when to look at the floor in front of the robot,
which the level camera cannot see. The search covers a window of at most
6\,m around the robot, plans to the closest expanded state when the goal
cannot be reached, and moves a goal inside an obstacle or a keep-out disk to the nearest free
cell within 0.8\,m. The robot commits to a plan and replans when the plan
runs out, the robot drifts from it by more than 5\,cm or 5$^\circ$, a
remaining swept point becomes forbidden, the estimated remaining cost rises
by more than 30\%, or a forward step is refused or fails to move.

\paragraph{Learned step risk.} Geometry from a single forward camera misses
thin legs, overhangs, and low clutter. A small step-risk CNN (three 3$\times$3
convolutions and two fully connected layers, 27\,KB) maps an egocentric
1.6$\times$1.6\,m patch of the grid (binary obstacle, floor, and unseen channels) to
the probability that the next forward step ends in a collision. It is
trained offline on forward steps from executor-only rollouts on train-split
episodes in 60 scenes, labeled with the collisions the simulator recorded in those training
rollouts; steps with a person within 0.5\,m of the robot body are excluded.
Steps from 51 scenes (95{,}977) are used for training and steps from the
other nine (15{,}108) for early stopping. At test time it sees only our own
map.

\subsection{Training the navigator}
\label{sec:training}
All rollouts are drawn from the 10{,}681 HA-R2R train episodes (of 10{,}819, in 61
scenes) whose annotated geodesic start-to-goal distance is at least 4.5\,m,
with the map executor in the loop. Starting from the public SimpleVLN
checkpoint, our navigator results from three rounds of RFT, 30 steps
of GRPO, and a final round of RFT, each stage starting from the checkpoint
kept at the previous stage.

\paragraph{RFT rounds.} Each round samples 2{,}000 training episodes
(stratified by floor change), runs two rollouts per episode at temperature
0.7 with the current model, and keeps at most one rollout per episode: one
that stopped within the 3\,m success radius, did not exit that radius
without stopping, used at most 400 actions, and produced only well-formed
outputs, preferring fewer queries. The model's own outputs at every query of
the kept rollouts become supervised targets (queries that request
\texttt{STOP} are duplicated). We train a LoRA~\cite{lora} adapter (rank 8,
$\alpha=16$, on the language model, vision encoder, and vision-language
merger) with AdamW (learning rate $10^{-4}$, effective batch 8) for half an
epoch and merge it into the weights.

\paragraph{GRPO.} GRPO starts from the third RFT checkpoint. Each step samples 32
training episodes with 8 rollouts each (temperature 1.0), adding up to 32
more episodes when fewer than 24 groups contain both arriving and
non-arriving rollouts. The reward is
arrival-based: $+1$ plus a small bonus for stopping close when the agent
stops within 3\,m, a potential-based progress term, and penalties of
0.1--0.2 for wrong stops, leaving the goal zone without stopping,
unparsable outputs, and never stopping. Each query's advantage is its
rollout's reward minus the mean reward of the other rollouts in its group,
plus a local progress term for non-\texttt{STOP} queries; advantages are
multiplied by 0 in groups where every rollout arrives and by 0.5 in groups
where none arrives. We optimize one
rank-32 LoRA ($\alpha=64$) on the language model and merger, continued
across steps, with AdamW (20 warmup updates, learning rate $10^{-5}$), the
probability ratio clipped to $[0.8, 1.3]$, no KL penalty, and up to 1{,}500
queries per step, merging it into the weights after every step. The final
RFT round starts from the checkpoint after 30 steps.

\paragraph{Validation use.} Validation episodes were used only for
evaluation and for selecting checkpoints and executor settings, never for
gradient updates.

\subsection{Rule compliance}
At test time the navigator and the executor use only the instruction, the
official front RGB and depth, the simulator agent pose (permitted in this
track), and the action budget, plus detections from a public pretrained
YOLOX-nano model;
the episode ID only sets the decoding seed. Neither reads human motion files, ground-truth goals or distances, the
navigation mesh, or the simulator's collision flag. Each episode is run
once, with no rewinding or selection among runs.

\section{Experiments and Results}
\label{sec:exp}
\paragraph{Official result.}
Our team placed fifth in Track~2 on the 3{,}408 Phase-2 test episodes.
The organizers reran our code and verified its reproducibility.

\paragraph{Local evaluation.}
We evaluated all five settings in Table~\ref{tab:ablation} without
look-around on a fixed subset of 300 \texttt{val\_unseen} episodes.
This subset covers all 11 scenes
and approximates the full split's mix of floor changes. We replayed
the actions in the official runtime using the same action-dependent
timing for all five settings. We used the score in Sec.~\ref{sec:intro}
with an estimated CR denominator of $300 \times 1{,}593 / 1{,}839$,
based on the proportion of human-influenced episodes in the full split.
We also used this subset for model selection, so small differences
may not generalize to unseen test episodes.

\begin{table}[t]
  \centering
  \caption{Local results on the same 300 \texttt{val\_unseen} episodes.
  Each row builds on the previous one. NE is in meters. The last row
  uses the verified navigator checkpoint. These scores are from local
  replay, separate from the Phase-2 test ranking.}
  \label{tab:ablation}
  \small
  \setlength{\tabcolsep}{2.9pt}
  \begin{tabular}{@{}lccccc@{}}
    \toprule
    Setting & SR$\uparrow$ & NE$\downarrow$ & CR$\downarrow$ & TCR$\downarrow$ & Score$\uparrow$ \\
    \midrule
    SimpleVLN (public)     & 0.237 & \textbf{4.05} & 0.789 & 32.26 & 20.58 \\
    + map executor         & 0.430 & 4.54 & 0.239 & 0.907 & 38.57 \\
    + RFT (three rounds)   & 0.470 & 4.43 & 0.139 & 0.327 & 43.41 \\
    + GRPO (30 steps)      & \textbf{0.503} & 4.10 & \textbf{0.115} & \textbf{0.293} & \textbf{46.62} \\
    + final RFT round      & 0.490 & 4.28 & 0.139 & 0.347 & 45.05 \\
    \bottomrule
  \end{tabular}
\end{table}

\paragraph{Executor and training effects.}
In Table~\ref{tab:ablation}, public SimpleVLN executes its predicted
actions directly. Adding the executor raises SR from 0.237 to 0.430
and reduces CR from 0.789 to 0.239. The mean adjusted collision
count falls from 32.26 to 0.907 per episode. However, NE rises from
4.05 to 4.54\,m. Thus, more episodes meet the success criterion even
as the average final distance increases. Holding the executor fixed,
three RFT rounds raise the score from 38.57 to 43.41. GRPO adds
another 3.21 points to reach 46.62, the highest score in Table~\ref{tab:ablation}.
On this subset, the GRPO checkpoint outperforms the final RFT
checkpoint on all five metrics.

\begin{samepage}
\paragraph{Checkpoint selection.}
With look-around enabled, final RFT and GRPO were nearly tied in a
separate local evaluation on all 1{,}839 \texttt{val\_unseen} episodes
(47.55 vs.\ 47.53). Of these two variants, we ran final RFT first on
the Phase-2 test set because it exhausted the 500-action budget less
often (148 vs.\ 227 validation episodes). We submitted the final RFT
results and deferred the GRPO run with look-around. Our submission
used look-around, which is off by default in the reproducibility package.
We report the final RFT checkpoint because the organizers used it to
verify our system.
\par\end{samepage}

\paragraph{Stopping errors.}
On the 300-episode subset, the final RFT round lowers the local score
by 1.57 points to 45.05.
The number of episodes that use all 500 actions falls from 36 to 22.
This count includes three successes for GRPO and one for the final
checkpoint. By contrast, the number of episodes ending with
\texttt{STOP} outside the 3\,m goal radius before action 500 rises
from 103 to 124. Of these, the navigator requested 84 stops with GRPO
and 99 with final RFT. The remaining 19 and 25, respectively, were
automatic stops after three idle queries.

Of the 151 GRPO successes, 123 remain successful after the final
round, and 24 new successes bring the total to 147. In 20 of the 28
lost successes, the agent stops outside the radius before action 500.
Conversely, 16 such stops become successes. On episode 459, for instance,
GRPO stops 0.96\,m from the goal after 64 actions. The final
checkpoint stops 4.15\,m away after 43 actions. Neither run incurs
an adjusted collision. Across all 300 episodes, mean NE rises
from 4.10 to 4.28\,m and the number of episodes with an adjusted
collision increases from 30 to 36.

\begin{figure}[!t]
  \centering
  \includegraphics[width=\linewidth]{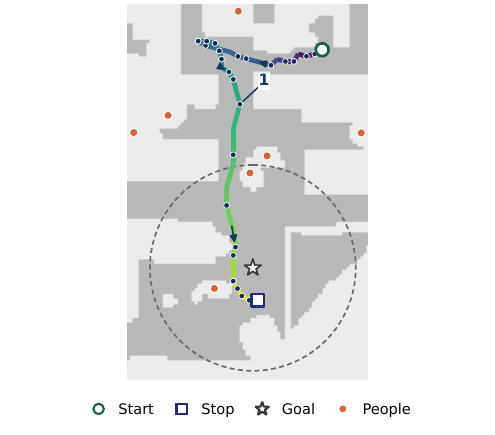}
  \caption{Local validation trajectory for the final checkpoint.
  The path runs from dark to light. Small dots mark navigator queries.
  Marker 1 locates the query in Fig.~\ref{fig:framework}.
  Orange dots show people within 3\,m of the path, all stationary in
  this episode. We added the simulator floor plan (gray for navigable
  space), goal, 3\,m success radius and people after replay.
  The agent has no access to these annotations.}
  \label{fig:results}
\end{figure}

\paragraph{Recovering from an unreachable goal.}
In Fig.~\ref{fig:results}, the instruction asks the agent to leave
a bedroom, pass a couple in conversation and stop near a chair.
At query 21, the executor steers right to pass the couple. Later,
the planner reports unreachable local goals at queries 25--31.
At queries 27, 29 and 31, a fallback right turn changes the view.
The agent resumes forward motion at query 32 and stops 0.96\,m from
the goal after 132 actions and 35 queries, with zero recorded collisions.
This trace shows how a local planning failure can be resolved before
the episode ends.

\section{Conclusion}
Separating route interpretation from motion planning raised the local
score from 20.58 for public SimpleVLN to 38.57 with the map executor.
Training the navigator with that executor brought the final score to
45.05, a gain of 24.47 points over the public model on the same 300
\texttt{val\_unseen} episodes used for selection. The final RFT round reduced the number of
episodes that used the full budget, yet more runs ended with an
early stop outside the goal radius. A priority for future work is to verify arrival
before committing to \texttt{STOP}. Predicting how people move could
also improve on our current use of their last observed positions.

\subsection*{Declaration of Generative AI Use}
The authors used generative AI tools to assist with drafting, revising,
and reviewing the English text of this report. The authors take full
responsibility for its content.

\par\medskip
\noindent{\textbf{Data license.} Figures~\ref{fig:framework} and~\ref{fig:results} use Matterport3D
data under its \href{https://matterport.com/legal/matterport-end-user-license-agreement-academic-use-model-data}{\underline{noncommercial academic license}}.\par}
\bibliographystyle{plainnat}
\begingroup
\raggedright
\bibliography{references}
\endgroup
\end{document}